\documentclass[journal]{IEEEtran}
\usepackage{xcolor}
\usepackage{dsfont}
\usepackage{cite}
\usepackage{amsmath}
\usepackage{amssymb}
\usepackage{amsfonts}
\usepackage{graphicx}
\usepackage{textcomp}
\usepackage{float}
\usepackage{soul}
\usepackage{booktabs}
\usepackage{multirow}
\usepackage{array}
\usepackage{tabularx}

\usepackage{algorithm}
\usepackage{algorithmic}

\usepackage{dblfloatfix}
\usepackage{placeins}

\usepackage{balance}

\usepackage{url}
\usepackage[
    colorlinks = true,
    linkcolor  = blue,
    citecolor  = blue,
    urlcolor   = blue,
    bookmarks  = true
]{hyperref}
\hypersetup{
    pdfauthor  = {Fiza Pathan, Sudhanshu Kakkar, Azizul Haque, Prajakta Belsare, Moh. Khalid Hasan},
    pdftitle   = {Recovery Misread as Relapse: Benchmarking Temporal Trajectory Blindness in Automated Multi-Label Mental Health Screening},
    pdfsubject = {Mental Health NLP, IEEE JBHI}
}
        
\usepackage{microtype}

\begin{document}

\bstctlcite{IEEEexample:BSTcontrol}
\raggedbottom

\title{\title{Recovery Misread as Relapse: Benchmarking Temporal Trajectory Blindness in Social Media Mental Health Screening}}

\author{
    Fiza~Pathan$^{1}$,
    Sudhanshu~Kakkar$^{2}$,
    Azizul~Haque$^{2}$,~\IEEEmembership{Student Members,~IEEE,}\\
    Prajakta~Belsare$^{3}$,~\IEEEmembership{Senior~Member,~IEEE,}
    and~Moh~Khalid~Hasan$^{3}$,~\IEEEmembership{Member,~IEEE}
\thanks{$^{1}$ F. Pathan is with the School of Computing, Stevens Institute of
Technology, Hoboken, NJ 07030 USA (e-mail: fizapathan2102@gmail.com).}
\thanks{$^{2}$ S. Kakkar and A. Haque are with the Department of Applied Artificial
Intelligence, Stevens Institute of Technology, Hoboken, NJ 07030 USA (e-mail: emsudhanshu@gmail.com; meazizul.ai@gmail.com).}
\thanks{$^{3}$ P. Belsare and M. K. Hasan are with the Department of Computer
Science, James Madison University, Harrisonburg, VA 22807 USA (e-mail:
belsarpp@jmu.edu; dwtn6r@jmu.edu).}
\thanks{This work has been submitted to the IEEE for
possible publication. Copyright may be transferred
without notice, after which this version may no longer
be accessible.}
}

\maketitle

\begin{abstract}
Automated social media screening is increasingly explored to identify people
needing mental health support. Consider this post: ``Last year I was depressed
and hopeless, crying every night and pushing everyone away. These days I'm
doing much better.'' Despite several signs of distress, the writer describes
improvement. A model relying on such signs may flag this person while missing
others still struggling. To our knowledge, there is hardly any dataset in the
literature that records whether a narrative moves toward or away from
distress, so such errors are rarely measured. We introduce EmoCorpus, 30{,}192
Reddit posts annotated for seven conditions aligned with the Diagnostic and
Statistical Manual of Mental Disorders, recovery stage and narrative
direction. We used a large language model to produce the labels, and about
one-third were manually reviewed. Then, we propose EmoBeat, a hierarchical
transformer that reads up to 960 tokens, supervises tense per region,
up-weights present-tense regions and penalizes depression predictions on
recovering posts. We then compare two versions of EmoBeat with nine other
classifiers, from word-based models to transformers. On improving or
recovered posts, every model underperforms relative to its overall results.
Models incorrectly identify depression in 12\% to 30\% of posts without it and
miss it in 20\% to 38\% of posts with it. The proposed EmoBeat shifts this
balance toward fewer false alarms, with the lowest false positive rate of all
models (12\%, against 20\% for a standard transformer). Removing either the
present-tense weighting or the depression penalty raises it to 17\%.
\end{abstract}

\begin{IEEEkeywords}
Benchmark dataset, depression, DSM-5, hidden stratification, mental health
screening, narrative direction, natural language processing, recovery, social
media, threshold calibration, transformers.
\end{IEEEkeywords}

\section{Introduction}
\label{sec:intro}

Mental disorders affected an estimated 1.2 billion people worldwide in 2023
\cite{who2026mental}. An estimated 746{,}000 people die by suicide each year,
and suicide is the second leading cause of death among 15--29-year-olds
\cite{who2025suicide}. Social media has become a primary space for mental
health self-disclosure \cite{dechoudhury2013}. Automated classification of
this language is increasingly proposed for population-scale monitoring and
early-intervention triage \cite{deepmentalhealth2023,calvo2017}.

To judge whether a person needs support today, a screening system needs to
consider both how they felt in the \emph{past} and how they feel \emph{now}.
Its decision affects whether scarce clinical attention reaches someone in
crisis or someone who has already recovered. Consider two posts:
\vspace{2mm}
\begin{quote}
\textbf{Post A} (recovery): \textit{``\textbf{I used to feel hopeless every
morning}, but \textbf{lately} things have been getting better.''}

\smallskip
\textbf{Post B} (deterioration): \textit{``\textbf{I used to feel} fine
\textbf{every morning}, but \textbf{lately} I feel \textbf{hopeless} all the
time.''}
\end{quote}

\vspace{2mm}
\noindent Both posts use nearly the same words, such as
``hopeless'', ``every morning'' and ``lately''. A model that relies mainly on
which words appear may therefore treat them as similar. However, post A describes recovery and would be labeled Normal, meaning that it shows no
current condition. The post B describes deterioration and would be labeled
Depression. The difference lies in the direction in which the narrative moves
through time, which we call its \emph{temporal trajectory} (or narrative
direction). (Both posts are constructed for illustration; all reported
results are computed on real test posts.)

Current evaluations cannot show whether screening models tell such posts
apart, for two reasons. First, to the best of our knowledge, hardly any mental
health dataset labels the temporal trajectory of a post. Without these labels,
researchers cannot separate recovery posts from other posts and test models on
them alone. Second, recovery posts make up a small share of the data. In the
corpus we build for this study, only 18.9\% of posts describe improvement or
recovery. A model can therefore misclassify many of these posts while its
overall score barely changes.

We address both problems. For the first, we build EmoCorpus, a dataset of
30{,}192 Reddit posts. Each post is labeled with its recovery stage, its
temporal trajectory and multi-label conditions aligned with the Diagnostic and
Statistical Manual of Mental Disorders (DSM-5) \cite{dsm5}. For the
second, we propose a \emph{trajectory-stratified evaluation protocol}, which
tests models on improving or recovered posts separately. Errors on these posts
are then no longer hidden by the rest of the test set. We then use this
protocol to compare eleven models, from bag-of-words classifiers to
transformers. All models are trained on the same data split and evaluated in
the same way. On 556 test posts annotated as improving or recovered, we obtain
three main findings.

\phantomsection\label{find:1}
\textit{Finding 1: all eleven models perform worse on recovery posts than
their overall scores suggest.} Among the improving or recovered posts, some
are labeled Normal, meaning that they show no current condition. We first
measure how well each model identifies these Normal posts. For this, we use
the area under the receiver operating characteristic curve (ROC-AUC). ROC-AUC
measures how often a model gives a higher score to a post that has a label
than to a post that does not. It is 100 when the model always does so and 50
when it does no better than chance, and it does not depend on any decision
threshold. Compared with the full test set, Normal ROC-AUC on improving or
recovered posts is 6.54 to 10.53 points lower. This drop is statistically
significant for every model (all 95\% confidence intervals exclude zero).
Because ROC-AUC does not use a threshold, this result indicates that the drop
comes from how the models represent recovery narratives, and adjusting
thresholds cannot remove it.

\phantomsection\label{find:2}
\textit{Finding 2: on recovery posts, models make errors in both directions.}
In practice, a model flags a condition when its score for that condition
passes a cut-off, called the decision threshold. We tune this threshold for
each model on the validation set and then look at Depression, the most common
condition in EmoCorpus. With these thresholds, the drop in
\hyperref[find:1]{Finding~1} leads to two types of error. Among improving or
recovered posts that show no depression, models wrongly flag Depression on
12.06\% to 29.76\%. Among those that still show signs of depression, models
miss 19.67\% to 38.25\%. The first error adds unnecessary alerts for
clinicians, and the second leaves people who still need support undetected.

\phantomsection\label{find:3}
\textit{Finding 3: transformer-based models differ mainly in how they balance
the two errors.} Next, we use ROC-AUC for the Depression label to measure how
well each model tells apart recovering posts that still show depression from
those that do not. The six transformer-based models are about equally good at
this: the differences between them are not statistically significant. What
differs is where each model ends up between the two errors of
\hyperref[find:2]{Finding~2}, that is, how many false alarms it raises
compared with how many cases it misses. We call this balance its
\emph{operating point}. At one end, a model raises false alarms on 12.06\% of
non-depressed posts but misses 33.33\% of depressed ones. At the other end, a
model raises false alarms on 20.38\% but misses only 19.67\%. The thresholds
are tuned on the whole validation set, where recovery posts are a small
minority, so the balance on recovery posts is not chosen on purpose. It
follows from tuning for all posts, and overall scores do not reveal it. In
practice, a deployed model's balance on recovery posts is therefore typically
neither measured nor chosen explicitly.

To test whether a model designed to follow the temporal trajectory reduces
these errors, we propose EmoBeat. EmoBeat is a hierarchical transformer: it
divides a post into regions, encodes each region and combines them into one
representation. It reads up to 960 tokens, so that the end of a long post,
where the writer may describe how they feel now, is not cut off. EmoBeat adds
five temporal components to this encoder. Among them, it learns the tense of
each region and gives more attention weight to present-tense regions. During
training, we also penalize it for flagging Depression on recovering posts
labeled Normal. The DistilRoBERTa variant of EmoBeat has the lowest false
alarm rate of all eleven models, 12.06\% against 20.38\% for BERT-base-CLS, a
standard transformer. Our leave-one-out ablation, which removes one component
at a time, shows that two components produce this effect: the present-tense
attention bias and the recovery penalty. Removing either raises the false
alarm rate to 17.16\%. None of the five components improves how well the
model separates depressed from non-depressed recovering posts. These results
show which of these components can be adjusted to control the balance between
the two errors. They also indicate that better separation requires changing
how the encoder represents recovery narratives.

Taken together, these findings show that a model's overall score is not
enough to judge how it behaves on recovery narratives. These narratives need
to be annotated and evaluated separately. The main contributions of this paper
are as follows.

\begin{enumerate}

\item \textit{A trajectory-annotated corpus.} We introduce EmoCorpus
(Section~\ref{sec:dataset}), 30{,}192 Reddit posts from 14 communities. Each
post is labeled with seven DSM-5-aligned conditions, one of six temporal
trajectory categories and one of four recovery stages. The labels were
produced by a large language model, and about one-third of the posts were
reviewed manually. To our knowledge, it is the first corpus that allows model
performance to be measured separately on recovery narratives. We document the
full annotation pipeline and report agreement for each annotation layer. The
corpus, the annotation prompt and all model predictions will be released for
research use under a data-use agreement upon publication.

\item \textit{A trajectory-stratified evaluation protocol.} We propose a
protocol that scores improving or recovered posts separately from the full
test set (Section~\ref{sec:experiments}). Using it, we provide, to our
knowledge, the first measurement of what we call \emph{trajectory blindness}.
All eleven models perform worse on these posts than their overall scores
suggest, even under a threshold-free measure. This drop leads to both false
Depression alarms and missed depression (Section~\ref{sec:trajectory}).

\item \textit{EmoBeat, a temporally supervised hierarchical transformer.} We
propose EmoBeat (Section~\ref{sec:method}), which adds five temporal
components to a 960-token hierarchical encoder. Its DistilRoBERTa variant has
the lowest Depression false alarm rate on recovering posts among all eleven
models. Our ablation (Section~\ref{sec:mechanism}) identifies the two
components that control the balance between false alarms and missed cases. It
also shows that the other three have no measurable effect.

\item \textit{The operating-point finding.} We show that transformer-based
models do not differ significantly in separating depressed from non-depressed
recovering posts. They differ mainly in their operating point
(Section~\ref{sec:trajectory}), and overall scores do not reveal this
difference. We therefore recommend tuning thresholds on improving or recovered
validation posts. A deployment can then choose the balance between false
alarms and missed cases explicitly.

\end{enumerate}

Section~\ref{sec:related} reviews related work.
Sections~\ref{sec:dataset}--\ref{sec:experiments} present EmoCorpus, EmoBeat
and the evaluation protocol. Sections~\ref{sec:results}--\ref{sec:mechanism}
report overall, trajectory-stratified and ablation results.
Sections~\ref{sec:discussion}--\ref{sec:conclusion} discuss implications,
limitations and ethics.

\section{Related Work}
\label{sec:related}

\subsection{Mental Health Text Classification}
\label{sec:related-classification}

Automated mental health classification from social media has been studied
since the CLPsych shared tasks on depression and post-traumatic stress
disorder (PTSD) detection on Twitter \cite{clpsych2018} and on triage in
peer-support forums \cite{milne2016}. Early systems combined hand-crafted
linguistic features with classical classifiers
\cite{coppersmith2014,schwartz2014}. Learned representations then replaced
these features, first in convolutional \cite{kim2014textcnn} and recurrent
\cite{depressiondl2018} networks and later in pre-trained transformers
\cite{transformer2017,bert2019}, including for suicide risk assessment
\cite{matero2019,weissenbacher2019}. MentalBERT and MentalRoBERTa
\cite{mentalbert2021}, pre-trained on 13.7 million sentences from Reddit
mental health communities, made domain-adaptive pre-training a common way to
improve results. In all of this work, a model maps a post, or a user's
posting history, to one or more diagnostic categories, and the temporal
trajectory of the narrative is not part of the prediction target. We keep this
task definition and measure what it misses when one post describes both past
illness and present wellness.

\subsection{Temporal Modeling}
\label{sec:related-temporal}

Prior work has modeled temporal information mostly \emph{between} posts, for
example with time-aware transformers over post timestamps
\cite{timeaware2020}, phase-aware emotional representations \cite{phase2021},
hyperbolic temporal user embeddings \cite{sawhney2021} and early-detection
settings \cite{losada2016,sadeque2018,longitudinalmentalhealth2022}. These
methods require a user's posting history, which many screening settings do not
have, such as crisis-line transcripts, intake forms, single-post triage and
anonymous disclosures. Within a single post, standard models combine all words
into one representation without distinguishing tense, so a past-tense sentence
about an illness that has ended and a present-tense sentence about current
wellness carry equal weight. To our knowledge, no prior work supervises the
temporal trajectory within a single post. EmoBeat is designed for this
single-post setting (Section~\ref{sec:method}).

\subsection{Evaluation Practice and Hidden Stratification}
\label{sec:related-evaluation}

Oakden-Rayner et al. \cite{oakdenrayner2020hidden} showed that medical imaging
models with strong overall performance can fail on clinically important
subsets of patients that overall scores do not reveal. They called this
\emph{hidden stratification} and showed that it can be detected only by
annotating these subsets. CheckList \cite{ribeiro2020checklist} makes a
similar point for natural language processing (NLP): accuracy on a held-out
test set does not fully describe what a model can do. In mental health NLP,
critiques have questioned whether social media prediction tasks measure what
they claim to measure \cite{ernala2019,chancellor2020methods} and whether the
resulting models generalize \cite{harrigian2020}. To our knowledge, they have
not examined whether performance is consistent across clinically different
\emph{states} of the same condition, such as active illness and recovery.
EmoCorpus makes this test possible, and our improving or recovered posts form
such a hidden stratum.

\subsection{Corpora and Annotation for Trajectory}
\label{sec:related-corpora}

Multi-label learning, in which one example can carry several labels, suits
psychiatric comorbidity, where a person has more than one condition
\cite{multilabelsurvey2014,tsoumakas2007multi}. Existing corpora, however,
label either users or single conditions. SMHD \cite{cohan2018smhd} covers nine
conditions but labels at the user level, so each post inherits its author's
diagnosis whatever the post itself says. Reddit depression detection has
remained largely single-label and post-level
\cite{pirina2018,tadesse2019,socialmentalhealth2020}. Change over time has been
tracked across users \cite{dechoudhury2013} or communities
\cite{low2020,chancellor2016quantifying}, and annotated, if at all, over
windows of a user's posts. The closest resource, RSDD-Time
\cite{macavaney2018}, labels 598 self-reported depression-diagnosis posts with
how recently the diagnosis occurred and whether the condition is still
present. These labels describe the current state of one condition, without
the temporal trajectory, a recovery stage or co-occurring conditions.
EmoCorpus labels each post from its own text. Its condition labels are the
prediction targets, and its temporal trajectory and recovery stage labels
define the subsets on which predictions are evaluated. To our knowledge, no
prior corpus provides all three layers together
(Table~\ref{tab:corpus_comparison}).

\begin{table}[t]
\caption{Annotation layers in prior mental health corpora. ML: multi-label
conditions; TT: temporal trajectory; RS: recovery stage; $\sim$: partial.
Sizes use each corpus's own unit and are not directly comparable. The
comparison concerns the annotation layers each corpus provides.}
\label{tab:corpus_comparison}
\centering
\footnotesize
\setlength{\tabcolsep}{6pt}
\renewcommand{\arraystretch}{1.2}
\begin{tabular}{llccc}
\hline
\textbf{Dataset} & \textbf{Size (unit)} & \textbf{ML} & \textbf{TT} & \textbf{RS} \\
\hline
CLPsych 2015 \cite{clpsych2018}  & 1{,}746 users     & $\times$   & $\times$ & $\times$ \\
eRisk \cite{lin2017}             & 887 users         & $\times$   & $\times$ & $\times$ \\
SMHD \cite{cohan2018smhd}        & 20{,}406 users    & \checkmark & $\times$ & $\times$ \\
SAD \cite{sad2021}               & 6{,}850 sentences & $\times$   & $\times$ & $\times$ \\
RSDD-Time \cite{macavaney2018}   & 598 posts         & $\times$   & $\sim$   & $\times$ \\
\textbf{EmoCorpus (ours)}        & \textbf{30{,}192 posts} & \checkmark & \checkmark & \checkmark \\
\hline
\end{tabular}
\end{table}

\section{EmoCorpus}
\label{sec:dataset}

\subsection{Corpus Construction}

We collected posts published between 2018 and 2025 from fourteen public
Reddit communities using the Arctic Shift API \cite{arcticshift2024},
following established ethical practice for public social media health data
\cite{benton2017,harrigian2021}. Eight communities focus on specific
conditions: r/depression, r/SuicideWatch, r/anxiety, r/bipolar, r/BPD,
r/BorderlinePDisorder, r/stress and r/mentalhealth. In the other six, writers
often describe recovery: r/MentalHealthRecovery, r/selfharm,
r/EatingDisorders, r/OpiatesRecovery, r/stopdrinking and r/benzorecovery. We
included this second group to obtain enough posts that describe past distress
followed by present improvement, which this study depends on. These
communities add recovery narratives without adding new condition labels. We
removed posts with no text. About 0.3\% of the remaining posts contain
off-topic content, such as non-English or platform-generated text, mostly in
the Normal class. We kept these posts in all experiments to avoid selecting
data after seeing results, and they will be flagged when the corpus is
released. Finally, we split the corpus into training (24{,}151 posts),
validation (3{,}016) and test (3{,}025) sets in an 80/10/10 ratio, preserving
the label distribution in each set.

\subsection{Temporal Arc and Recovery Stage Labels}
\label{sec:arc-taxonomy}

Besides the condition labels, each post carries two labels that describe its
temporal trajectory (counts in Table~\ref{tab:dataset_stats}). The first is
its \emph{temporal arc}, which records the direction of the narrative. Each
post receives one of six arcs:

\begin{table}[t]
\caption{EmoCorpus statistics. Label percentages sum to more than 100\%
because posts can carry several labels.}
\label{tab:dataset_stats}
\centering
\footnotesize
\setlength{\tabcolsep}{4pt}
\begin{tabular}{lrr}
\hline
\textbf{Statistic} & \textbf{Value} & \textbf{(\%)} \\
\hline
\multicolumn{3}{l}{\textit{Corpus}} \\
Total posts        & 30{,}192 &      \\
Training split     & 24{,}151 & 80.0 \\
Validation split   &  3{,}016 & 10.0 \\
Test split         &  3{,}025 & 10.0 \\
\hline
\multicolumn{3}{l}{\textit{Label distribution}} \\
Normal             &  6{,}871 & 22.8 \\
Depression         & 12{,}199 & 40.4 \\
Suicidal           &  6{,}926 & 22.9 \\
Anxiety            & 10{,}102 & 33.5 \\
Bipolar            &  4{,}811 & 15.9 \\
Personality Disorder &  5{,}327 & 17.6 \\
Stress             & 12{,}123 & 40.2 \\
\hline
\multicolumn{3}{l}{\textit{Multi-label statistics}} \\
Single-label posts & 13{,}051 & 43.2 \\
Multi-label posts  & 17{,}141 & 56.8 \\
Mean labels/post   &     1.93 &      \\
\hline
\multicolumn{3}{l}{\textit{Recovery stage}} \\
Stage 0 (no signal)       & 15{,}853 & 52.5 \\
Stage 1 (active distress) &  8{,}647 & 28.6 \\
Stage 2 (improving)       &  4{,}580 & 15.2 \\
Stage 3 (full recovery)   &  1{,}112 &  3.7 \\
\hline
\multicolumn{3}{l}{\textit{Temporal arc}} \\
Mixed temporal             & 12{,}403 & 41.1 \\
Present-focused            &  7{,}758 & 25.7 \\
Past-focused               &  3{,}485 & 11.5 \\
No temporal marker         &  3{,}388 & 11.2 \\
Recovery arc (past$^-$/present$^+$) & 2{,}809 &  9.3 \\
Deterioration arc (past$^+$/present$^-$) & 349 & 1.2 \\
\hline
\multicolumn{3}{l}{\textit{Post length (words)}} \\
Mean       & 149.5 & \\
Median     & 109.0 & \\
Std dev    & 122.8 & \\
95th pctile &  408 & \\
\hline
\end{tabular}
\end{table}

\begin{itemize}
    \item \textit{Recovery arc} (past$^-$/present$^+$): past distress followed
        by present improvement, as in Post A in Section~\ref{sec:intro}.
  \item \textit{Deterioration arc} (past$^+$/present$^-$): past wellness
        followed by present decline, as in Post B.
  \item \textit{Mixed temporal}: references to both past and present without
        a clear direction. This is the most common arc.
  \item \textit{Present-focused}, \textit{past-focused} and \textit{no
        temporal marker}.
\end{itemize}

\noindent The second is its \emph{recovery stage}, assigned with a rubric
anchored to severity: Stage~0 (no signal), Stage~1 (active distress), Stage~2
(improving) and Stage~3 (full recovery). Posts at Stage~2 or~3 form the
improving or recovered posts on which we evaluate models separately.

\subsection{Annotation Pipeline and Agreement}

\textit{Annotation procedure.} We used a large language model, Gemini 3.1
Pro, to annotate every post. Posts were sent in batches of 100, and each post
was labeled independently from its own text. A single structured prompt
assigns all three layers: the DSM-5-aligned conditions, the temporal arc and
the recovery stage. We built the prompt from DSM-5 diagnostic criteria
\cite{dsm5}. It specifies criteria for each condition, rules that keep
labels consistent with each other and a recovery-stage rubric anchored to
severity. The prompt will be released with the corpus. Community membership
decides which posts enter the corpus. It is never used as a label or as model
input. The first author then reviewed about 10{,}000 posts (33\% of the
corpus) by hand, over-sampling recovery-arc posts and Stage~3 posts, where
label errors matter most clinically. All corrections added missing labels,
and none reversed an existing one. The added labels were co-occurring
conditions the model had missed, for example Anxiety or Stress alongside
Depression, and Normal for everyday posts left without a label. The number of
corrections was not recorded.

\textit{Agreement study.} To estimate label quality, we re-annotated 200
posts on all three layers without seeing the existing labels. We drew the
posts by stratified sampling in five groups: 60 recovery-arc posts, 30 Stage~3
posts, 30 posts labeled mainly Normal, 30 posts labeled Suicidal and 50 random
posts. All were intended to come from outside the manually reviewed subset.
Records of that review were not kept, so some overlap cannot be fully ruled
out. The study measures raw agreement with a single reviewer. It is not
corrected for chance agreement and does not measure agreement among multiple
annotators (Section~\ref{sec:limitations}).

\begin{itemize}
  \item \textit{DSM-5 conditions:} 197 of 200 posts agreed (98.5\%), counting
        a post as agreeing only when all seven labels matched.
  \item \textit{Recovery stage:} 194 of 200 posts agreed (97.0\%).
  \item \textit{Temporal arc:} 151 of 200 posts agreed (75.5\%). Of the 49
        disagreements, 31 fall on the 72 recovery-arc posts in the sample,
        43\% of them against 14\% of the other posts. On these 31 posts, the
        reviewer judged the writer's present state to be still partly
        negative, and 29 of them carry Stage~0 or~1. The more reliable stage
        layer therefore also indicates that they do not describe current
        recovery. Recovery-arc posts make up 36\% of the sample but only 9.3\%
        of the corpus (Table~\ref{tab:dataset_stats}), so arc agreement across
        the whole corpus is likely higher.
\end{itemize}

\noindent For these reasons, we define the improving or recovered test posts
by recovery stage, as those at Stage~2 or~3 ($n{=}556$). Stage agreement is
higher than arc agreement (97.0\% against 75.5\%). This set also contains 172
Normal posts, more than four times the 40 in the set defined by temporal arc
alone ($n{=}268$), so results on the Normal label are more precise. We keep
the arc-defined set as a sensitivity analysis (Section~\ref{sec:trajectory}).

\begin{figure}[t]
\centering
\includegraphics[width=0.86\linewidth]{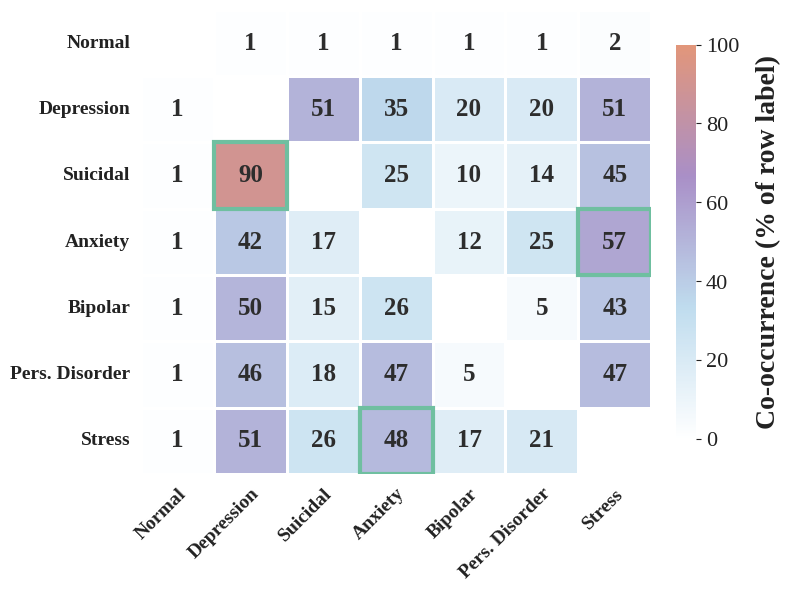}
\caption{Label co-occurrence. Each cell gives the percentage of posts with the
row label that also carry the column label, so the matrix is not symmetric.
Outlined cells mark the strongest pairs.}
\label{fig:cooccurrence}
\end{figure}

\begin{figure}[t]
\centering
\includegraphics[width=0.94\linewidth]{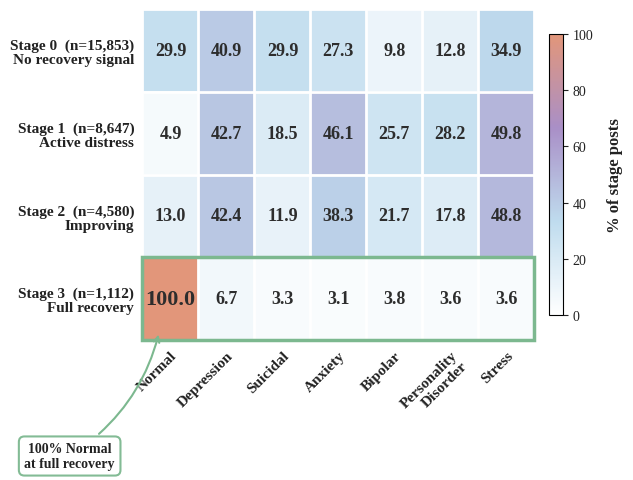}
\caption{Label prevalence by recovery stage, as the percentage of posts at
each stage that carry each label.}
\label{fig:stage_prevalence}
\end{figure}

Across the corpus, the condition labels are clinically plausible. Of the
Suicidal posts, 90\% also carry Depression, and 57\% of Anxiety posts also
carry Stress, while each clinical label appears on at most 2\% of Normal posts
(Fig.~\ref{fig:cooccurrence}). All Stage~3 posts carry the Normal label
(Fig.~\ref{fig:stage_prevalence}). This follows from how the protocol defines
full recovery, so it shows that the protocol was applied consistently but is
not independent evidence of label quality.

\section{Methodology}
\label{sec:method}

\subsection{Problem Formulation}

Let $\mathcal{D} = \{(x_i, y_i)\}_{i=1}^{N}$ denote EmoCorpus, where $x_i$ is
the text of post $i$ and $y_i \in \{0,1\}^7$ is its multi-label vector over
the seven DSM-5-aligned conditions. Each post also carries a recovery stage
$s_i \in \{0,1,2,3\}$ and one of six temporal arcs $a_i$
(Section~\ref{sec:arc-taxonomy}). Every model outputs a probability for each
label,
\begin{equation}
\hat{y}_i = \sigma(z_i) \in [0,1]^7,
\label{eq:main_output}
\end{equation}
where $z_i$ are the model's logits and $\sigma$ is the sigmoid function. The
classical baselines output probabilities directly. A model predicts label $k$
as present if $\hat{y}_{i,k} \geq t^*_k$, where $t^*_k$ is a threshold for
that label tuned on the validation set (Section~\ref{sec:eval-metrics}). The
improving or recovered posts are $\{i : s_i \geq 2\}$, and we evaluate models
on them separately.

\subsection{Architecture Overview}

\begin{figure*}[t]
\centering
\includegraphics[width=0.94\textwidth]{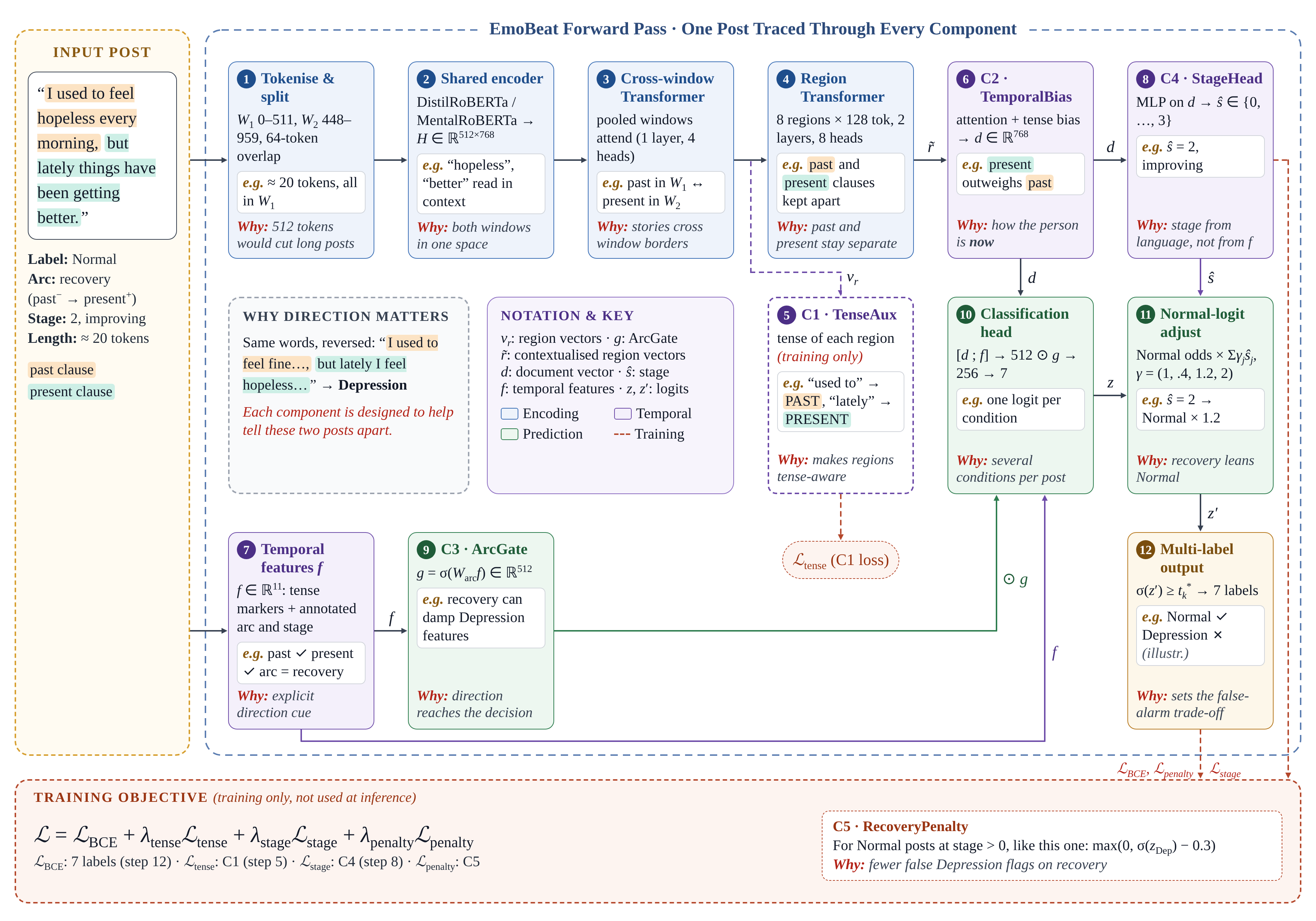}
\caption{EmoBeat architecture (DistilRoBERTa-Temporal), traced on an
illustrative post. Up to 960 tokens are split into two 512-token windows
(64-token overlap) and encoded by a shared backbone. TenseAux (C1) supervises
the tense of each region vector $v_r$ before the Region Transformer;
TemporalBias (C2) adds a tense-indexed bias to region attention; ArcGate (C3)
gates the classification head with the temporal feature vector $f$; StageHead
(C4) predicts recovery stage and rescales the odds of Normal; RecoveryPenalty
(C5) penalizes Depression probability above 0.3 on training posts labeled
Normal at stage $>$0. Dashed elements act only in training.
Section~\ref{sec:mechanism} reports which components have measurable effects.}
\label{fig:architecture}
\end{figure*}

EmoBeat adds five temporal components (C1--C5) to a hierarchical encoder that
reads up to 960 tokens (Fig.~\ref{fig:architecture}). It addresses two
limitations of standard encoders on posts that describe change over time.
First, the usual 512-token limit \cite{beltagy2020longformer} cuts off the end
of long posts, where a recovery narrative may describe the present. Second,
standard pooling gives past- and present-tense content equal weight
(Section~\ref{sec:related-temporal}). Like Hierarchical Attention Networks
\cite{yang2016han}, EmoBeat combines text in stages, although its structure
differs. It splits the encoded sequence into fixed-length regions and combines
them with attention that depends on each region's tense. Because the input is
encoded as two overlapping windows, a cross-window transformer connects them,
similar to the segment-level transformer in hierarchical long-document models
\cite{hierarchical2020}.

\subsection{Encoding Long Posts}

EmoCorpus posts have a median length of 128 RoBERTa subword tokens, and 5.4\%
exceed the usual 512-token limit (95th percentile: 524 tokens). EmoBeat reads
up to 960 tokens, so only 0.5\% of posts are cut. One shared encoder processes
two overlapping windows, $\mathcal{W}_1$ (tokens 0--511) and $\mathcal{W}_2$
(tokens 448--959):
\begin{equation}
H_j = \text{Enc}_\theta(\mathcal{W}_j) \in \mathbb{R}^{512\times768}, \quad j \in \{1,2\}.
\label{eq:window_encode}
\end{equation}
We combine the token vectors of a token set $\mathcal{R}$ into one vector with
learned attention over its non-padding tokens:
\begin{equation}
\text{Pool}(H, \mathcal{R}) = \sum_{t\in\mathcal{R}} \alpha_t h_t, \quad
\alpha_t = \frac{\exp(q^\top h_t)}{\sum_{t'\in\mathcal{R}}\exp(q^\top h_{t'})},
\label{eq:region_pool}
\end{equation}
where $q \in \mathbb{R}^{768}$ is a learned query. To share context between
the two windows, we pool each window as a whole and pass the two window
vectors through a one-layer, four-head Cross-Window Transformer:
\begin{equation}
[\tilde{v}_{1}, \tilde{v}_{2}] =
\text{CW-Transformer}\big([\text{Pool}(H_1, \mathcal{W}_1), \text{Pool}(H_2, \mathcal{W}_2)]\big).
\label{eq:crosswindow}
\end{equation}
Next, we split each window into four 128-token regions, giving eight regions
in total. Region $r$ of window $j$ is represented as
$v_r = \text{Pool}(H_j, \mathcal{R}_r) + 0.1\,\tilde{v}_j$, which adds a small
amount of context from the whole window. A two-layer, eight-head Region
Transformer with sinusoidal position encodings then contextualizes the eight
regions into $\tilde{r}_1,\ldots,\tilde{r}_8$. The tense components C1 and C2
operate on these regions (Section~\ref{sec:tense}).

\subsection{Tense Supervision Components}
\label{sec:tense}

\textit{C1 -- TenseAux.} C1 teaches the model to recognize the tense of each
region, so that past and present content can be treated differently. A linear
head predicts the tense of region $r$:
\begin{equation}
\hat{t}_r = \text{softmax}\big(W_{\text{tense}}v_r + b_{\text{tense}}\big) \in \mathbb{R}^3.
\label{eq:tenseaux}
\end{equation}
It is trained with rule-based labels $\tau_r \in \{\text{PAST},
\text{PRESENT}, \text{FUTURE}\}$. We assign the post's $n$ sentences in order
to eight groups of $\lceil n/8\rceil$ sentences, and group $r$ supervises
region $r$. Each group is labeled from its tense markers: FUTURE if only
future markers occur, PAST if past markers occur without present markers, and
PRESENT otherwise, including empty groups. The loss is
\begin{equation}
\mathcal{L}_{\text{tense}} = -\frac{1}{R}\sum_{r=1}^{R}\log \hat{t}_{r,\tau_r},
\quad R=8,
\label{eq:tense_loss}
\end{equation}
averaged over the eight regions and the batch. Its weight decreases over
training, $\lambda_{\text{tense}} = [0.5, 0.5, 0.3, 0.1, 0.1, \ldots]$ per
epoch, so that the classification loss dominates later epochs.

\vspace{2mm}
\textit{C2 -- TemporalBias.} C2 makes the model give more weight to
present-tense content when it combines the regions into one document vector.
It adds a learnable bias $b = [b_{\text{past}}, b_{\text{present}},
b_{\text{future}}]$, initialized to $[-0.5, +0.5, 0.0]$, to each region's
attention score according to the region's rule-based tense label $\tau_r$.
These labels are computed from the text, so they are also available at test
time:
\begin{equation}
\beta_r = \frac{\exp(u^\top\tilde{r}_r + b_{\tau_r})}
{\sum_{r'}\exp(u^\top\tilde{r}_{r'} + b_{\tau_{r'}})}, \qquad
d = \sum_{r=1}^{R}\beta_r\tilde{r}_r \in \mathbb{R}^{768},
\label{eq:temporalbias}
\end{equation}
where $d$ is the document vector. After training, the gap
$b_{\text{present}} - b_{\text{past}}$ is $+0.908$ for DistilRoBERTa-Temporal
and $+0.987$ for MentalRoBERTa-Temporal, close to its initial value of $1.0$.
Section~\ref{sec:mechanism} shows that C2 is one of the two components that
change the balance between false alarms and missed cases.

\subsection{Arc and Stage Conditioning Components}

\textit{C3 -- ArcGate.} C3 lets temporal information control the
classification head directly. It uses an 11-dimensional temporal feature
vector $f$, which contains binary flags for past-tense and present-tense
markers, their product, a keyword-based cue for deterioration, an indicator
that the post's recovery stage is above~0, and a six-dimensional one-hot
encoding of the post's temporal arc. Four dimensions (the two tense flags,
their product and the deterioration cue) are computed from the post text. The
other seven come from the annotation. In all reported results, $f$ is read
from the annotation, including for the comparison models without temporal
supervision (Section~\ref{sec:experiments}), whose classification head also
uses it. For EmoBeat and its ablations, this gains at most 0.47 Macro F1 over
computing $f$ from text (Section~\ref{sec:mechanism}).

The document vector is concatenated with $f$, giving
$c = [d; f] \in \mathbb{R}^{779}$, and a gate is computed from $f$ alone:
\begin{equation}
g = \sigma\big(W_{\text{arc}}f + b_{\text{arc}}\big) \in \mathbb{R}^{512}.
\label{eq:arcgate}
\end{equation}
The gate can rescale the hidden units of the classification head, for example
to suppress units that predict Depression on recovery-arc posts.
Section~\ref{sec:mechanism} tests whether it does. With dropout $\delta_p$ at
rate $p$ and layer normalization LN, the head is
\begin{align}
h_1 &= \text{LN}\Big(\text{GELU}\big(W_1\,\delta_{0.2}(\text{LN}(c)) + b_1\big) \odot g\Big), \label{eq:head1}\\
h_2 &= \text{LN}\Big(\text{GELU}\big(W_2\,\delta_{0.15}(h_1) + b_2\big)\Big), \label{eq:head2}\\
z &= W_3\,\delta_{0.1}(h_2) + b_3, \label{eq:head3}
\end{align}
with $W_1 \in \mathbb{R}^{512\times779}$, $W_2 \in \mathbb{R}^{256\times512}$
and $W_3 \in \mathbb{R}^{7\times256}$.

\vspace{2mm}
\textit{C4 -- StageHead.} C4 uses the predicted recovery stage to adjust how
likely the model is to assign the Normal label. A two-layer multilayer
perceptron (MLP) with hidden size 128 predicts the recovery stage from the
document vector $d$:
\begin{equation}
\hat{s} = \text{softmax}\Big(W^{(s)}_2\,\text{GELU}\big(W^{(s)}_1\,
\text{LN}(d) + b^{(s)}_1\big) + b^{(s)}_2\Big) \in \mathbb{R}^4.
\label{eq:stagehead}
\end{equation}
C4 does not receive $f$, because $f$ contains an indicator that the stage is
above~0, which would let C4 read the stage from one input dimension. It must
therefore learn the stage from the text. The predicted stage then rescales the
odds of Normal:
\begin{equation}
z'_{\text{Normal}} = z_{\text{Normal}} + \log\,\text{clip}\Big(\textstyle\sum_{j=0}^{3}\gamma_j\hat{s}_j,\;0.1,\;5\Big),
\label{eq:normalgate}
\end{equation}
with $\gamma = [1.0, 0.4, 1.2, 2.0]$ for no signal, active distress,
improving and full recovery. We set these values in advance from the stage
definitions and did not tune them.

\vspace{2mm}
\textit{C5 -- RecoveryPenalty.} C5 directly discourages Depression
predictions on recovering posts that show no depression. C3 and C4 make lower
Depression and higher Normal scores on such posts possible, and C5 enforces
them during training. It adds a loss on the set $\mathcal{T}$ of posts
labeled Normal at recovery stage $>$0 (1{,}733 training posts; 2{,}134 in the
whole corpus):
\begin{equation}
\mathcal{L}_{\text{penalty}} = \frac{1}{B}\sum_{i \in \mathcal{B}\cap\mathcal{T}}
\max\big(0,\, \sigma(z_{i,\text{Dep}}) - 0.3\big),
\label{eq:recoverypenalty}
\end{equation}
where $\mathcal{B}$ is the set of posts in a mini-batch and $B$ is its size.
The penalty is zero when the model's Depression probability for such a post
is at most 0.3, and it grows with the probability above that value. The
threshold 0.3 is fixed. We raised the weight $\lambda_{\text{penalty}}$ once
during development, from 0.3 to 1.0, because 0.3 left the Depression logit
unchanged. We did not tune it further. Section~\ref{sec:mechanism} shows that
C5, together with C2, changes the balance between false alarms and missed
cases.

\subsection{Training Objective and Configuration}
\label{sec:training}

The total loss is
\begin{equation}
\mathcal{L} = \mathcal{L}_{\text{BCE}} + \lambda_{\text{tense}}\mathcal{L}_{\text{tense}}
+ \lambda_{\text{stage}}\mathcal{L}_{\text{stage}} + \lambda_{\text{penalty}}\mathcal{L}_{\text{penalty}},
\label{eq:total_loss}
\end{equation}
where $\mathcal{L}_{\text{BCE}}$ is multi-label binary cross-entropy on the
final logits, with positive-class weights $w_k$:
\begin{equation}
\mathcal{L}_{\text{BCE}} = -\frac{1}{7N}\sum_{i=1}^{N}\sum_{k=1}^{7}
\Big[w_k\,y_{ik}\log\hat{y}_{ik} + (1-y_{ik})\log(1-\hat{y}_{ik})\Big].
\label{eq:bce_loss}
\end{equation}
Each $w_k$ is the ratio of negative to positive posts over the full corpus:
3.39 for Normal, 1.47 for Depression, 3.36 for Suicidal, 1.99 for Anxiety,
5.28 for Bipolar, 4.67 for Personality Disorder and 1.49 for Stress. EmoBeat
uses values within 0.01 of these. The comparison models without temporal
supervision (Section~\ref{sec:experiments}) use values computed on the
training split, which differ by at most 0.04, so including validation and
test label counts has no practical effect. $\mathcal{L}_{\text{stage}}$ is
class-weighted cross-entropy over Stages 1--3, with
$\phi = [0.553, 1.044, 4.259]$ to compensate for the small number of Stage~3
posts (898 in training):
\begin{equation}
\mathcal{L}_{\text{stage}} = -\frac{\sum_{i\in\mathcal{S}}\phi_{s_i}\log\hat{s}_{i,s_i}}
{\sum_{i\in\mathcal{S}}\phi_{s_i}}, \quad \mathcal{S} = \{i : s_i > 0\}.
\label{eq:stage_loss}
\end{equation}
Its per-epoch weight is $\lambda_{\text{stage}} = [0.0, 0.0, 0.1, 0.2, 0.3,
0.3, \ldots]$, so stage supervision starts only after the condition labels
have been partly learned.

We train two variants of EmoBeat. DistilRoBERTa-Temporal uses
distilroberta-base \cite{sanh2019distilbert}, with 6 layers, 82.1M encoder
parameters and 96.9M parameters in total. MentalRoBERTa-Temporal uses the
domain-adapted mental-roberta-base \cite{mentalbert2021}
(Section~\ref{sec:related-classification}), with 12 layers, 124.6M encoder
parameters and 139.5M in total. The pair compares general and domain-adapted
pre-training under the same temporal supervision, although the encoders also
differ in depth and learning rate.

We use AdamW with weight decay $10^{-2}$. The learning rates are
$2\times10^{-5}$ for the DistilRoBERTa encoder, $10^{-5}$ for the
MentalRoBERTa encoder, $3\times10^{-4}$ for the Cross-Window and Region
Transformers, attention pooling and TemporalBias, $10^{-3}$ for TenseAux, and
$5\times10^{-4}$ for StageHead, ArcGate and the classification head. The
effective batch size is 16 ($8\times2$ gradient accumulation). We use 8\%
linear warmup followed by linear decay, gradient clipping at 1.0, and at most
25 epochs with early-stopping patience of 6. A weighted sampler over-samples
Stage~3 posts by $7\times$ and Stage~2 posts by $1.5\times$. We keep the
checkpoint with the best validation Micro F1, which was reached at epoch 12
for DistilRoBERTa-Temporal and epoch 9 for MentalRoBERTa-Temporal. Their runs
stopped at epochs 18 and 15 and took 2.5\,h and 4.1\,h. Finally, we tune
per-label thresholds on the validation predictions of the kept checkpoint.

\section{Experimental Design}
\label{sec:experiments}

\subsection{Models and Training}
\label{sec:architectures}

We evaluate eleven models in four families on the same EmoCorpus split
(Table~\ref{tab:results_main}).

\textit{Classical models.} We use term frequency--inverse document frequency
(TF-IDF) features with logistic regression (LR), a support vector machine
(SVM) and multinomial naive Bayes (MNB). All three use unigrams and bigrams,
50{,}000 features and one-vs-rest classification. LR and SVM use balanced
class weights, with $C{=}0.5$ and $C{=}0.1$. We apply Platt scaling to the SVM
so that it outputs probabilities, which lets us compute ROC-AUC and tune
thresholds for it as for the other models.

\textit{Static-embedding models.} TextCNN-GloVe \cite{kim2014textcnn} and a
bidirectional long short-term memory network (BiLSTM-GloVe) use 300-dimensional
GloVe embeddings \cite{glove2014} and read up to 200 tokens. Both are trained
with Adam (learning rate $10^{-3}$, batch size 64, at most 20 epochs).

\textit{Transformer models.} BERT-base-CLS \cite{bert2019} and
MentalRoBERTa-CLS \cite{mentalbert2021} classify from the representation of
the first token ([CLS]) and read up to 512 tokens. Their encoder learning
rates are $2\times10^{-5}$ and $10^{-5}$, with an effective batch size of 32
and at most 10 epochs. One encoder is general-domain and the other is
domain-adapted, although they also differ in base model.

\textit{Long-input models.} Four models read up to 960 tokens. They combine
two encoders, DistilRoBERTa and MentalRoBERTa, with and without the temporal
components. The \mbox{-Temporal} models are the two EmoBeat variants
(Section~\ref{sec:method}). The \mbox{-NoTemporal} models keep EmoBeat's
two-window encoder, cross-window transformer and ArcGate head, so they still
receive $f$. However, they pool the two windows directly, without the Region
Transformer or components C1, C2, C4 and C5. Every neural model keeps the
checkpoint with the best validation Micro F1.

The \mbox{-NoTemporal} models were trained with an earlier recipe: 6\%
warmup, class weights from the training split, no stage over-sampling and, for
DistilRoBERTa, a batch size of 16 without gradient accumulation. Their encoder
learning rates match those of EmoBeat. A comparison between an EmoBeat variant
and its \mbox{-NoTemporal} counterpart therefore reflects both the temporal
components and these recipe differences. Each model was trained once on this
split, without fixed random seeds.

\subsection{Metrics, Thresholds and Statistical Tests}
\label{sec:eval-metrics}

On the full test set (3{,}025 posts), we report Micro and Macro F1, macro
ROC-AUC, Hamming loss (the fraction of label decisions that are wrong) and
the F1 score of each label. For every model, we tune one threshold per label
on the validation set by grid search over $[0.10, 0.90]$ in steps of 0.01. For
the \mbox{-NoTemporal} models, the grid is $[0.10, 0.955]$ in steps of 0.005.

We then evaluate on the 556 improving or recovered test posts
(Section~\ref{sec:dataset}), which contain 183 posts with Depression and 373
without it. As sensitivity analyses, we also use three other sets: posts with
a recovery arc ($n{=}268$), recovery-arc posts at Stage~2 or~3 ($n{=}104$),
and Stage~3 posts only ($n{=}115$). All metrics are computed per post. On each
set, we report Normal F1, Normal ROC-AUC, the \emph{trajectory gap}, defined
as the full-test value minus the value on the set, and the Depression false
alarm rate and detection rate.

We report 95\% bootstrap confidence intervals from 2{,}000 resamples with a
fixed seed. For the trajectory gap, we resample the full test set and the
subset independently. This ignores their overlap and therefore makes the
interval wider. We test differences in ROC-AUC between models on the subset
with paired bootstrap intervals. To test whether two models make errors on
different posts, we use exact McNemar tests ($\alpha{=}0.05$), separately for
false alarms and missed cases. We compare every model with
DistilRoBERTa-Temporal, each EmoBeat variant with its \mbox{-NoTemporal}
counterpart, and each ablation with the full model, applying a Holm
correction across the five ablations. These tests compare two fixed sets of
predictions. They do not measure how much a model varies between training
runs. Finally, we evaluate the seven EmoBeat models (two variants and five
ablations) with $f$ computed from text, read from the annotation as in all
reported results, or set to zero (Section~\ref{sec:mechanism}).

\subsection{Evaluation Safeguards}
\label{sec:protocol}

We apply three safeguards that keep the comparison fair. Each changed the
results when we tested it, so we report its measured effect.

\textit{Stratified split.} All eleven models use the same stratified split,
with identical split files and the same number of test posts per label. In an
earlier baseline run, we split the corpus by row position. Because the source
file was ordered by label, that test set under-represented Personality
Disorder. The baselines then scored 10.5 to 13.9 points lower in Normal F1
(BERT-base-CLS: 67.94 against 78.47; MentalRoBERTa-CLS: 66.59 against 80.50),
which would have given the long-input models an unfair advantage.

\textit{Threshold tuning for every model.} We tune thresholds for all eleven
models, including the classical ones. At a fixed threshold of 0.5, TF-IDF+MNB
reaches only 23.5\% Normal F1 on the validation set, against 71.9\% with a
tuned threshold. Tuning only the neural models would therefore have
exaggerated the gap between model families.

\textit{Subset defined by the more reliable label.} We first defined the
improving or recovered subset by temporal arc ($n{=}268$) and then redefined
it by recovery stage ($n{=}556$), for the reasons given in
Section~\ref{sec:dataset}. All eleven models score higher on the
stage-defined set, by 7.90 Normal F1 points (MentalRoBERTa-Temporal, 63.53 to
71.43) to 17.67 points (TF-IDF+MNB, 38.81 to 56.48). The weakest models gain
the most (Spearman $\rho{=}{-}0.85$, $p{=}0.0008$, against overall Macro F1),
which is consistent with the arc-defined set containing more posts with
uncertain labels. The change does not favor EmoBeat: MentalRoBERTa-Temporal
gains the least of all eleven models, and DistilRoBERTa-Temporal (56.82 to
68.66) is at the median. The trajectory gap appears under both definitions
(Section~\ref{sec:trajectory}); only its size depends on label quality.

\section{Overall Results}
\label{sec:results}

Table~\ref{tab:results_main} reports overall test performance for all eleven
models, and Table~\ref{tab:per_label} gives the F1 score of each label.

\begin{table*}[t]
\caption{Overall test performance ($N{=}3{,}025$, tuned thresholds; Hamming
loss: lower is better). Best per column in bold. Tok.\ = input token budget.}
\label{tab:results_main}
\centering
\footnotesize
\setlength{\tabcolsep}{4pt}
\renewcommand{\arraystretch}{1.0}
\setlength{\aboverulesep}{0.4ex}\setlength{\belowrulesep}{0.4ex}
\begin{tabular}{@{}llccccc@{}}
\toprule
\textbf{Family} & \textbf{Model} & \textbf{Tok.} & \textbf{Micro F1} & \textbf{Macro F1} & \textbf{ROC-AUC} & \textbf{Hamming}$\downarrow$ \\
\midrule
\multirow{3}{*}{Classical}
 & TF-IDF+LR$^\ddagger$   & --- & 75.02 & 76.35 & 91.24 & 0.1485 \\
 & TF-IDF+SVM$^\ddagger$  & --- & 75.26 & 76.66 & 91.34 & 0.1446 \\
 & TF-IDF+MNB$^\ddagger$  & --- & 68.96 & 68.45 & 86.15 & 0.1797 \\
\midrule
\multirow{2}{*}{Static embedding}
 & TextCNN-GloVe & 200 & 74.92 & 76.68 & 91.19 & 0.1488 \\
 & BiLSTM-GloVe  & 200 & 76.09 & 77.61 & 91.55 & 0.1383 \\
\midrule
\multirow{2}{*}{Transformer}
 & BERT-base-CLS      & 512 & 80.67 & 82.38 & 94.25 & 0.1104 \\
 & MentalRoBERTa-CLS  & 512 & 81.76 & 83.45 & \textbf{94.89} & 0.1060 \\
\midrule
\multirow{4}{*}{Long-input}
 & DistilRoBERTa-NoTemporal$^\dagger$ & 960 & 80.86 & 82.55 & 93.79 & 0.1075 \\
 & MentalRoBERTa-NoTemporal$^\dagger$ & 960 & \textbf{82.24} & \textbf{83.69} & 94.50 & \textbf{0.1005} \\
 & DistilRoBERTa-Temporal (EmoBeat)  & 960 & 80.22 & 81.97 & 93.60 & 0.1131 \\
 & MentalRoBERTa-Temporal (EmoBeat)  & 960 & 81.56 & 83.26 & 94.20 & 0.1049 \\
\bottomrule
\end{tabular}

\vspace{3pt}
{\footnotesize $^\dagger$Scored from test predictions stored during training;
earlier training recipe (Section~\ref{sec:architectures}).
$^\ddagger$Refit at evaluation time. All other rows: re-inference of saved
checkpoints.\par}
\end{table*}

\begin{table*}[t]
\caption{Test F1 (\%) for each label. Dep.: Depression; Suic.: Suicidal;
Anx.: Anxiety; Bip.: Bipolar; PD: Personality Disorder. Best per label in
bold.}
\label{tab:per_label}
\centering
\footnotesize
\setlength{\tabcolsep}{4pt}
\renewcommand{\arraystretch}{1.0}
\setlength{\aboverulesep}{0.4ex}\setlength{\belowrulesep}{0.4ex}
\begin{tabular}{@{}llccccccc@{}}
\toprule
\textbf{Family} & \textbf{Model} & \textbf{Normal} & \textbf{Dep.} & \textbf{Suic.} & \textbf{Anx.} & \textbf{Bip.} & \textbf{PD} & \textbf{Stress} \\
\midrule
\multirow{3}{*}{Classical}
 & TF-IDF+LR  & 72.65 & 79.02 & 77.97 & 68.48 & 84.68 & 81.12 & 70.57 \\
 & TF-IDF+SVM & 73.03 & 79.34 & 79.08 & 68.29 & 85.30 & 81.49 & 70.08 \\
 & TF-IDF+MNB & 69.09 & 75.58 & 73.68 & 63.65 & 64.63 & 64.70 & 67.85 \\
\midrule
\multirow{2}{*}{Static embedding}
 & TextCNN-GloVe & 72.57 & 77.64 & 78.64 & 67.71 & 88.13 & 82.07 & 69.97 \\
 & BiLSTM-GloVe  & 73.90 & 78.88 & 78.96 & 70.31 & 88.40 & 81.89 & 70.95 \\
\midrule
\multirow{2}{*}{Transformer}
 & BERT-base-CLS     & 78.47 & 83.53 & 87.98 & 73.64 & 90.98 & 88.24 & 73.83 \\
 & MentalRoBERTa-CLS & \textbf{80.50} & \textbf{84.48} & 88.91 & 74.88 & 91.82 & 88.33 & 75.25 \\
\midrule
\multirow{4}{*}{Long-input}
 & DistilRoBERTa-NoTemporal          & 78.28 & 84.07 & 87.93 & 72.40 & \textbf{91.85} & 88.62 & 74.69 \\
 & MentalRoBERTa-NoTemporal          & 79.88 & 84.26 & 90.12 & \textbf{75.92} & 91.54 & 88.19 & \textbf{75.94} \\
 & DistilRoBERTa-Temporal (EmoBeat)  & 78.43 & 83.96 & 87.48 & 71.19 & 90.91 & 87.66 & 74.14 \\
 & MentalRoBERTa-Temporal (EmoBeat)  & 79.16 & 83.84 & \textbf{90.33} & 74.89 & 91.31 & \textbf{88.83} & 74.47 \\
\bottomrule
\end{tabular}
\end{table*}

\textit{Transformer-based models perform similarly.} Macro F1 rises from
68.45--76.66 for the classical models and 76.68--77.61 for the
static-embedding models to a narrow range of 81.97--83.69 for all six
transformer-based models. MentalRoBERTa scores higher than its counterpart in
every pair, for example 83.45 against 82.38 for BERT-base-CLS, although the
models in each pair differ in more than domain pre-training
(Section~\ref{sec:training}).

\textit{Temporal supervision does not raise overall scores.} Each EmoBeat
variant scores slightly below its \mbox{-NoTemporal} counterpart (Macro F1
81.97 against 82.55 for DistilRoBERTa, and 83.26 against 83.69 for
MentalRoBERTa). These differences are too small to interpret for single
training runs (Section~\ref{sec:limitations}). MentalRoBERTa-Temporal has the
highest Suicidal (90.33) and Personality Disorder (88.83) F1 of any model,
each by only 0.21. No EmoBeat variant leads Normal F1 or any overall metric.

\textit{Anxiety and Stress are the hardest labels}, with best F1 scores of
75.92 and 75.94, consistent with their frequent co-occurrence
(Fig.~\ref{fig:cooccurrence}). They are the two lowest-scoring labels for
every model except TF-IDF+MNB, where Bipolar (64.63) is second-lowest after
Anxiety (63.65).

Based on overall scores alone, MentalRoBERTa-NoTemporal or MentalRoBERTa-CLS
would be the natural choice for deployment. Section~\ref{sec:trajectory}
examines how the models behave on improving or recovered posts, which overall
scores do not show.

\section{Trajectory-Stratified Results}
\label{sec:trajectory}

\begin{table*}[t]
\centering
\caption{Performance on improving or recovered posts (recovery stage
$\geq$2, $n{=}556$). ROC-AUC columns do not depend on a threshold; F1,
detection rate (Det.) and false alarm rate (FA) use each model's tuned
thresholds. $\Delta$ = full test set minus subset. Brackets are 95\%
bootstrap intervals (2{,}000 resamples): on $\Delta$ for Normal ROC-AUC, and
on the subset value for Normal F1 and the false alarm rate. Normal F1 (Full)
repeats Table~\ref{tab:per_label}. Det.\ and FA are the shares of the 183
depressed and 373 non-depressed posts flagged as Depression.}
\label{tab:trajectory}
\footnotesize
\setlength{\tabcolsep}{4pt}
\begin{tabular}{llcccccccc}
\toprule
& & \multicolumn{3}{c}{Normal ROC-AUC} & \multicolumn{2}{c}{Normal F1}
  & \multicolumn{3}{c}{Depression} \\
\cmidrule(lr){3-5}\cmidrule(lr){6-7}\cmidrule(lr){8-10}
\textbf{Family} & \textbf{Model} & Full & Subset & $\Delta$ [95\% CI]
  & Full & Subset [95\% CI] & AUC & Det. & FA [95\% CI] \\
\midrule
\multirow{3}{*}{Classical}
 & TF-IDF+LR   & 91.06 & 83.16 &  7.90 [4.2, 11.9] & 72.65 & 58.78 [51.8, 65.2] & 83.21 & 78.69 & 29.76 [25.3, 34.5] \\
 & TF-IDF+SVM  & 91.00 & 83.38 &  7.62 [4.1, 11.6] & 73.03 & 62.71 [56.0, 68.7] & 83.39 & 77.05 & 26.81 [22.5, 31.5] \\
 & TF-IDF+MNB  & 89.97 & 80.90 &  9.07 [5.2, 13.3] & 69.09 & 56.48 [49.6, 63.0] & 78.92 & 61.75 & 21.72 [17.7, 25.9] \\
\midrule
\multirow{2}{*}{Static embedding}
 & TextCNN-GloVe & 91.77 & 81.69 & 10.08 [6.2, 14.1] & 72.57 & 61.74 [55.1, 67.6] & 82.83 & 75.96 & 23.86 [19.5, 28.1] \\
 & BiLSTM-GloVe  & 91.16 & 80.64 & 10.53 [6.3, 14.9] & 73.90 & 58.90 [51.8, 65.1] & 84.04 & 74.86 & 26.01 [21.5, 30.4] \\
\midrule
\multirow{2}{*}{Transformer}
 & BERT-base-CLS     & 95.23 & 88.66 & 6.57 [3.6, 9.6] & 78.47 & 67.50 [61.3, 72.8] & 87.52 & 80.33 & 20.38 [16.4, 24.4] \\
 & MentalRoBERTa-CLS & 95.46 & 88.93 & 6.54 [3.6, 9.9] & 80.50 & 72.29 [66.5, 77.6] & 88.32 & 78.69 & 17.69 [13.9, 21.7] \\
\midrule
\multirow{4}{*}{Long-input}
 & DistilRoBERTa-NoTemporal         & 94.34 & 86.06 & 8.28 [4.9, 12.0] & 78.28 & 68.25 [62.4, 74.0] & 87.10 & 70.49 & 13.94 [10.7, 17.6] \\
 & MentalRoBERTa-NoTemporal         & 95.23 & 88.57 & 6.66 [3.8, 9.9]  & 79.88 & 70.16 [64.2, 75.6] & 88.05 & 78.14 & 17.43 [13.6, 21.4] \\
 & DistilRoBERTa-Temporal (EmoBeat) & 94.40 & 86.41 & 7.99 [4.7, 11.6] & 78.43 & 68.66 [62.5, 74.2] & 87.69 & 66.67 & 12.06 [9.0, 15.6] \\
 & MentalRoBERTa-Temporal (EmoBeat) & 94.68 & 87.18 & 7.50 [4.3, 11.0] & 79.16 & 71.43 [65.7, 76.8] & 87.50 & 72.68 & 15.82 [12.0, 19.7] \\
\bottomrule
\end{tabular}
\end{table*}

\subsection{All Eleven Models Perform Worse on Recovery Posts}

\begin{figure*}[t]
\centering
\includegraphics[width=0.95\textwidth]{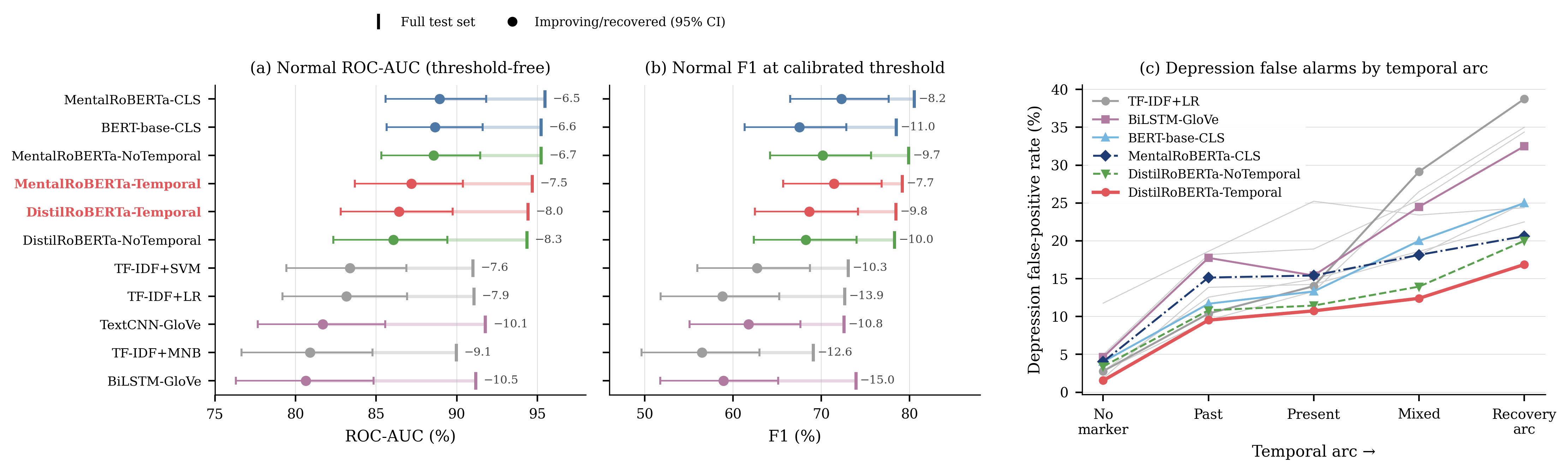}
\caption{Trajectory gap and false alarms by temporal arc. (a) Normal ROC-AUC
and (b) Normal F1 on the full test set and on improving or recovered posts,
with 95\% bootstrap intervals. (c) Depression false alarm rate by temporal arc
on the full test set; the deterioration arc ($n{=}33$) is omitted, and
selected models are shown in color.}
\label{fig:gap}
\end{figure*}

On the 556 improving or recovered test posts (Table~\ref{tab:trajectory}),
Normal ROC-AUC is 6.54 to 10.53 points lower than on the full test set, and
all eleven 95\% intervals on this gap exclude zero (Fig.~\ref{fig:gap}a).
Because ROC-AUC does not use a threshold, threshold tuning cannot explain the
gap, which appears with and without temporal supervision. At the tuned
thresholds, the gap becomes a Normal F1 drop of 7.73 to 15.00 points
(Fig.~\ref{fig:gap}b). Models with higher full-test Normal ROC-AUC lose less
(Spearman $\rho{=}{-}0.70$, $p{=}0.0165$, computed on unrounded values), but
every model still loses.

In Fig.~\ref{fig:gap}a and~\ref{fig:gap}b, each row shows the full-test value
as a tick and the value on improving or recovered posts as a dot. In
Fig.~\ref{fig:gap}a, the interval on the gap is drawn from the full-test
value, so an interval that ends before the tick means that the gap excludes
zero.

The gap remains under the other subset definitions. On the arc-defined set
($n{=}268$), the Normal F1 gap is larger, 15.63 to 30.28 points, with all
intervals excluding zero. All 115 Stage~3 test posts are labeled Normal, yet
DistilRoBERTa-Temporal recognizes only 80 of them (recall 69.6\%). On
recovery-arc posts at Stage~2 or~3 ($n{=}104$), its Normal F1 is 68.57. Label
quality therefore changes the size of the gap, and the gap appears under
every definition.

The gap is also not explained by topic. Posts about substance use, eating
disorders or self-harm, the topics that the recovery communities contribute,
make up 31.8\% of the improving or recovered posts but 12.6\% of the other
test posts. After we remove all of them by keyword matching, 379 posts remain,
107 of them Normal. The Normal ROC-AUC gap then widens to 7.7 to 12.9 points
across all eleven models, and every 95\% interval still excludes zero.

\subsection{Errors in Both Directions}

On improving or recovered posts, models falsely flag Depression on 12.06\% to
29.76\% of posts without it and miss 19.67\% to 38.25\% of posts with it
(Table~\ref{tab:trajectory}). False alarms also depend on the temporal arc.
Across the full test set, ten of the eleven models raise the most false alarms
on recovery-arc posts, up to 38.75\%, against at most 11.76\% on posts with no
temporal marker (Fig.~\ref{fig:gap}c). The exception, TF-IDF+MNB, peaks on
present-focused posts (25.23\% against 24.38\% on recovery-arc posts).

\subsection{Similar Discrimination, Different Operating Points}

\begin{figure*}[!tb]
\centering
\includegraphics[width=0.80\textwidth]{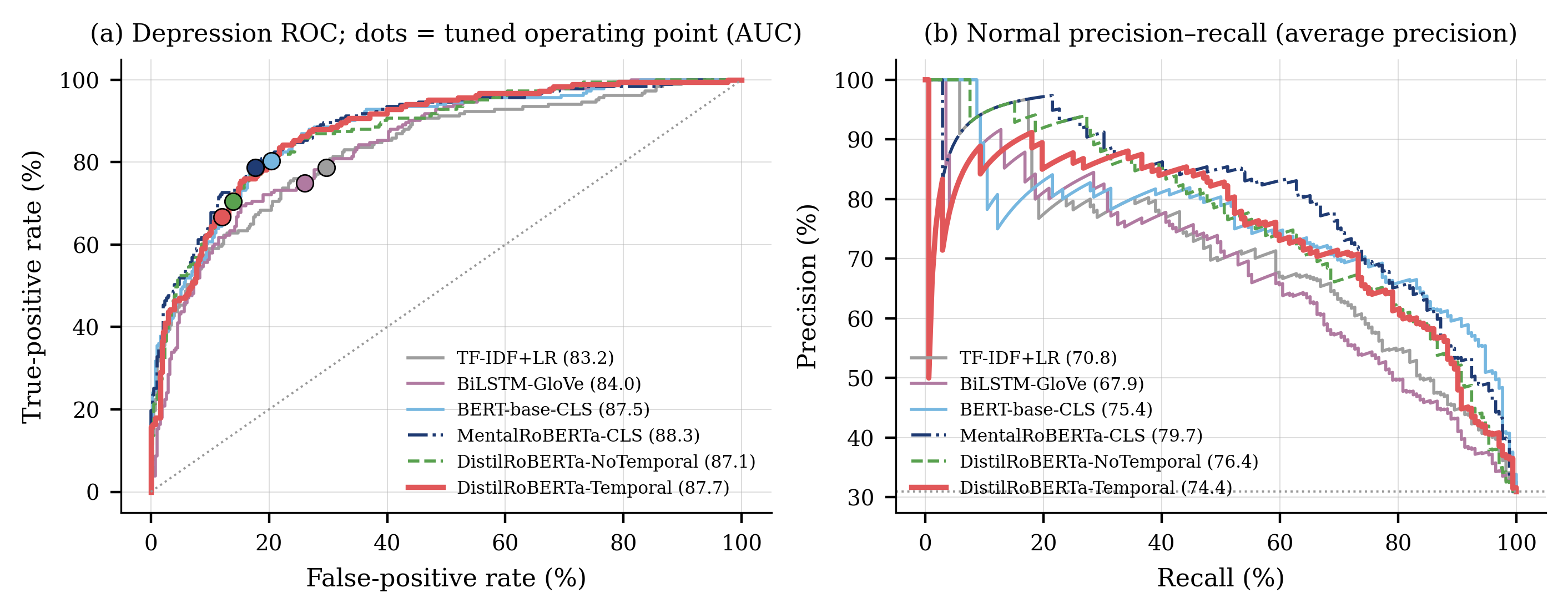}
\caption{Improving or recovered posts, six representative models.
(a) Depression ROC curves, with each model's operating point at its tuned
threshold. (b) Normal precision--recall curves; the dotted line marks Normal
prevalence (30.94\%). Legends give AUC in (a) and average precision in (b).}
\label{fig:roc}
\end{figure*}

Among the six transformer-based models, Depression ROC-AUC on improving or
recovered posts ranges only from 87.10 to 88.32. Their 95\% bootstrap
intervals all overlap: the highest lower bound, 85.19, is below the lowest
upper bound, 90.23. Paired bootstrap intervals on the AUC difference include
zero for all 15 pairs, so the models do not differ significantly in
discrimination. In Fig.~\ref{fig:roc}a, their ROC curves nearly coincide,
while their operating points lie at different places along them.

The operating points, however, differ. DistilRoBERTa-Temporal flags 12.06\%
of non-depressed recovering posts and detects 66.67\% of depressed ones,
whereas BERT-base-CLS flags 20.38\% and detects 80.33\%. Paired McNemar tests
confirm both differences. DistilRoBERTa-Temporal raises fewer false alarms
than BERT-base-CLS, MentalRoBERTa-CLS and TF-IDF+LR ($p{<}0.0001$,
$p{=}0.0025$ and $p{<}0.0001$) and misses more depressed posts than each of
them ($p{=}0.0001$, $0.0003$ and $0.0032$). Neither EmoBeat variant differs
from its \mbox{-NoTemporal} counterpart in either direction (DistilRoBERTa:
$p{=}0.2962$ for both; MentalRoBERTa: $p{=}0.4177$ and $0.0639$).
DistilRoBERTa-Temporal also does not recognize recovery better than its
counterpart (Normal average precision 74.4 against 76.4;
Fig.~\ref{fig:roc}b).

The operating point is set by thresholds tuned on validation data in which
improving or recovered posts are a minority (18.9\% of the corpus). As a
result, models with similar discrimination end up with different balances
between false alarms and missed cases. Overall scores still rank the model
families correctly: Macro F1 follows Normal F1 on improving or recovered posts
across all eleven models (Spearman $\rho{=}0.91$, $p{=}0.0001$). Among the
transformer-based models, however, overall scores do not reveal the operating
point, which is where these models differ.

\section{Ablation of EmoBeat's Components}
\label{sec:mechanism}

\begin{table}[t]
\setlength{\tabcolsep}{3pt}
\centering
\caption{Leave-one-out ablation of DistilRoBERTa-Temporal on improving or
recovered posts ($n{=}556$; 373 without and 183 with Depression). Each row
removes one component from training and inference. AUC does not depend on a
threshold; FA (false alarm rate), Det.\ (detection rate) and F1 use tuned
thresholds. Counts in parentheses.}
\label{tab:ablation}
\footnotesize
\begin{tabular}{lcccccc}
\toprule
 & \multicolumn{3}{c}{Depression} & Normal & \multicolumn{2}{c}{$p$ (Holm)} \\
\cmidrule(lr){2-4}\cmidrule(lr){6-7}
Variant & AUC & FA (n) & Det.\ (n) & F1 & FA & Miss \\
\midrule
Full (C1--C5)    & 87.69 & 12.06 (45) & 66.67 (122) & 68.66 & --- & --- \\
w/o C1 TenseAux  & 88.07 & 13.94 (52) & 69.40 (127) & 71.55 & 0.496 & 0.981 \\
w/o C2 TempBias  & 88.31 & 17.16 (64) & 75.41 (138) & 69.36 & \textbf{0.008} & \textbf{0.008} \\
w/o C3 ArcGate   & 88.06 & 15.55 (58) & 69.95 (128) & 68.01 & 0.105 & 0.981 \\
w/o C4 StageHead & 88.10 & 13.40 (50) & 69.40 (127) & 69.57 & 0.496 & 0.981 \\
w/o C5 RecovPen. & 87.71 & 17.16 (64) & 75.41 (138) & 70.03 & \textbf{0.007} & \textbf{0.008} \\
\bottomrule
\end{tabular}

\vspace{4pt}
\begin{minipage}{\columnwidth}
\scriptsize
$p$: exact McNemar test against the full model for Depression false alarms
(FA) and missed cases (Miss), Holm-adjusted across the five ablations.
Discordant false-alarm pairs (full model only/variant only) are 10/17, 8/27,
10/23, 13/18 and 7/26 for C1--C5. C2 and C5 have the same counts but differ
on individual posts (Depression thresholds 0.40 and 0.54); C1 and C4 share
only the detection rate.
\end{minipage}
\end{table}

We remove one component at a time from DistilRoBERTa-Temporal, in both
training and inference (Table~\ref{tab:ablation}). With single runs, testing
every combination of the five components would need 32 trainings, so we train
six models. Removing TemporalBias (C2) or RecoveryPenalty (C5) changes the
operating point in both directions. False alarms rise from 45 to 64 of the 373
non-depressed posts (12.06\% to 17.16\%), and detections rise from 122 to 138
of the 183 depressed posts (66.67\% to 75.41\%), with Holm-adjusted
$p{\leq}0.008$ in both directions. C2 and C5 are therefore the components that
give EmoBeat its low false alarm rate. Removing C1, C3 or C4 has no significant
effect. The ablations were trained for at most 8 epochs instead of 25. The full
model trained with this shorter recipe matches the 25-epoch model on improving
or recovered posts (42 against 45 false alarms, 121 against 122 detections;
$p{=}0.70$ and $1.00$), so the shorter recipe does not explain these changes.
Depression ROC-AUC stays between 87.69 and 88.31 for all six models, so C2 and
C5 move the operating point without improving discrimination. Normal F1 on
these posts is highest without TenseAux (71.55 against 68.66), a difference we
do not test and do not interpret as a component effect.

Two properties of the implementation may help explain why C1 and C4 have no
measurable effect. First, half of the test posts (50.3\%) fill only one
128-token region, so most regions contain only padding and share the same
vector. Tense supervision (C1) and the tense bias (C2) therefore act largely
on empty regions. On the 131 test posts whose only filled region is labeled
PAST, TemporalBias lowers the attention on that region from 35.1\% without
the bias to 28.6\%. Second, StageHead (C4) is never trained on Stage~0 and
assigns it probability 0.0000 on every test post. The 1{,}595 Stage~0 test
posts therefore receive a mean Normal factor (Eq.~\ref{eq:normalgate}) of
0.73 instead of the neutral 1.0. On Stages 1--3, the factor rises with the
true stage (0.57, 0.94 and 1.29), and stage accuracy is 71.6\% against a
61.1\% majority baseline. Removing C4 still has no significant effect.

The temporal feature vector $f$ has little effect. For the seven EmoBeat
models (two variants and five ablations), computing $f$ from text, reading it
from the annotation or setting it to zero changes Macro F1 by at most 0.54.
Reading $f$ from the annotation gives the highest score in six of the seven
models, by at most 0.47 over computing it from text
(Section~\ref{sec:method}). Without ArcGate, the three settings differ by at
most 0.02, so $f$ acts almost only through the gate.

The ablation therefore separates two kinds of effect. A pooling bias toward
present-tense content (C2) and a training loss on recovering Normal posts (C5)
control where the model places its decision boundary on recovery posts. None
of the five components changes how well the encoder ranks depressed against
non-depressed recovering posts. Section~\ref{sec:discussion} discusses what
this implies for future models.

\section{Discussion}
\label{sec:discussion}

\subsection{Implications for Deployment}

Our findings suggest three steps for teams that deploy a mental health
screening classifier. None of them requires retraining.

\textit{Report performance on improving or recovered posts alongside overall
performance.} For every model we evaluated, the full-test score overstates
performance on these posts. Reporting both shows the gap before deployment.

\textit{Choose the operating point explicitly.} Transformer-based models with
similar discrimination can reach very different balances between false alarms
and missed cases (Section~\ref{sec:trajectory}). We recommend tuning the
threshold on improving or recovered validation posts for the specific clinical
setting. A crisis-triage service may accept more false alarms in order to miss
fewer cases. A service that contacts people directly may give more weight to
false alarms, because a wrong flag reaches someone who has recovered.

\textit{Monitor recovery narratives as a separate subgroup.} Threshold tuning
cannot remove the gap (\hyperref[find:1]{Finding~1}), so recovery posts should
be tracked separately, with human review directed to them.

\subsection{Encoder Choice}

On improving or recovered posts, the six transformer-based models do not
differ significantly in separating depressed from non-depressed posts
(Section~\ref{sec:trajectory}). Within EmoBeat, DistilRoBERTa matches
MentalRoBERTa on this task (Depression AUC 87.69 against 87.50). It does so
with a 34\% smaller encoder (82.1M against 124.6M parameters), half the
encoder computation ($2 \times 6$ against $2 \times 12$ layers), shorter
training (2.5\,h against 4.1\,h) and no domain pre-training, and its
checkpoint is openly downloadable, whereas mental-roberta-base requires
access approval. For recognizing recovery itself, the domain-adapted encoders
score slightly higher. Normal ROC-AUC on these posts is 0.27 points higher for
MentalRoBERTa-CLS than for BERT-base-CLS (88.93 against 88.66), and 0.77
points higher for MentalRoBERTa-Temporal than for DistilRoBERTa-Temporal
(87.18 against 86.41). We did not test these small differences. Because the
encoders also differ in depth and learning rate (Section~\ref{sec:training}),
these comparisons do not isolate the effect of pre-training. Where depression
false alarms and missed cases matter most, the smaller general-domain encoder
is sufficient in our experiments.

\subsection{Implications for the Field}

The trajectory gap is an instance of hidden stratification
\cite{oakdenrayner2020hidden}: it becomes visible only once the subgroup is
annotated. Mental health benchmarks mostly report overall scores. Our results
show that such scores can rank model families correctly while hiding how
models behave on recovery posts. We therefore recommend that benchmarks
annotate temporal trajectory and report performance on recovery posts
separately.

For model design, the ablation shows what current temporal mechanisms can and
cannot do. A present-tense attention bias and a recovery penalty change the
balance between false alarms and missed cases, but none of the five
components improves how the encoder separates depressed from non-depressed
recovering posts (Section~\ref{sec:mechanism}). Improving this separation is
likely to require training objectives that act on the representation itself.
One option is contrastive or pairwise training on pairs of posts that share
most of their words but differ in temporal trajectory, like Posts A and B in Section~\ref{sec:intro}. Another is training data in which recovery
narratives are much better represented.

\subsection{Limitations}
\label{sec:limitations}

Our findings should be read with the following limitations in mind.

\textit{Annotation.} The labels were produced by a large language model, and
our agreement study compares them with a single human reviewer
(Section~\ref{sec:dataset}). No clinician designed or validated the labeling
scheme. Agreement among multiple independent annotators, especially for
recovery arcs, remains future work.

\textit{Sample size and training runs.} The improving or recovered test set
contains only 172 Normal posts, so the confidence intervals on this set are
wide. Because each model was trained once without fixed random seeds, small
differences in overall scores may reflect run-to-run variation. This applies,
for example, to the 0.43 and 0.58 Macro F1 points that separate each EmoBeat
variant from its control. Our paired tests compare fixed sets of predictions
and cannot account for this variation.

\textit{Control models.} We did not keep the checkpoints of the two
\mbox{-NoTemporal} models, so we scored them from the test predictions saved
during training. For the two EmoBeat variants, scores from saved predictions
differ from re-run inference by $+$0.22 (DistilRoBERTa) and $-$0.05
(MentalRoBERTa) Macro F1, so this procedure does not favor our architecture.
The classical baselines are refit at evaluation time, and their Macro F1
varies by less than 0.1 between runs.

\textit{Implementation of EmoBeat.} Section~\ref{sec:mechanism} describes two
implementation details that may limit the temporal components: empty regions
are not masked, and StageHead is never trained on Stage~0. In addition, the
sentence groups that supervise tense (Section~\ref{sec:tense}) are not
aligned with the token regions, so in short posts some tense labels fall on
regions that contain only padding. Fixing these is a natural next step for
EmoBeat. It would not change our main finding, because every baseline shows
the same drop.

\textit{Input length.} The model families read different amounts of text:
200, 512 or 960 tokens. Part of the difference between families on recovery
posts may therefore come from context length. Only 5.4\% of posts exceed 512
tokens, so this mainly concerns the two static-embedding models, which read
200 tokens.

\textit{Scope.} EmoCorpus contains only English-language Reddit posts, and we
have not tested whether our findings hold on other platforms or in clinical
text. We did not evaluate long-document models such as Longformer, or
instruction-tuned large language models. A fair evaluation of the latter would
require labels created independently by humans, because scoring a language
model against labels produced by a language model is circular.

None of these limitations is likely to explain our central finding. The drop
on recovery posts does not depend on any threshold, appears in all eleven
models, and persists under both definitions of the recovery subset and after
posts on recovery-related topics are removed.

\section{Conclusion}
\label{sec:conclusion}

We studied whether mental health screening models recognize improvement and
recovery in social media posts. To make this measurable, we introduced
EmoCorpus, 30{,}192 Reddit posts annotated for seven DSM-5-aligned conditions,
temporal trajectory and recovery stage, together with a protocol that
evaluates improving or recovered posts separately. We then proposed EmoBeat, a
hierarchical transformer with five temporal components, and compared it with
ten other classifiers.

On improving or recovered posts, all eleven models performed worse than their
overall scores suggested. Normal ROC-AUC fell by 6.54 to 10.53 points, a drop
that does not depend on the decision threshold. Models falsely flagged
Depression on 12.06\% to 29.76\% of these posts without it and missed 19.67\%
to 38.25\% of those with it. Transformer-based models did not differ
significantly in separating depressed from non-depressed recovering posts, and
differed mainly in their operating point. The DistilRoBERTa variant of EmoBeat
reached the lowest false alarm rate of all models, 12.06\% against 20.38\% for
BERT-base-CLS, and our ablation traced this to two components: the
present-tense attention bias and the recovery penalty.

These results show that overall scores alone are not enough to evaluate
screening models, and that performance on recovery narratives should be
reported separately. EmoCorpus, the evaluation protocol and all model
predictions will be released to support this practice.

\section*{Data Availability}
\phantomsection\label{sec:data}
EmoCorpus, with all three annotation layers, will be released for research use
under a data-use agreement upon publication. The release will include the full
annotation prompt and a dataset card that describes where the data came from,
limits use to research and explains how to request removal of a post. Each
model's tuned thresholds and per-post test-set probabilities will also be
released, together with the scripts that compute every results table and
figure from them.

\section*{Ethics Statement}

This study analyzes posts that their authors made publicly, under pseudonyms,
in public Reddit communities. We followed established guidance for research on
public social media health data \cite{benton2017,harrigian2021}. The study was
not submitted for institutional review, because it uses only publicly
available posts and involves no interaction with their authors. We did not
access private messages, restricted communities or account histories, and we
did not identify, contact or profile any author. We stored only the text of each post, and we did not collect user names,
handles or post identifiers. We keep the post text verbatim, because the
labels depend on its exact wording. For this reason, access will be limited
to research use under a data-use agreement (see \hyperref[sec:data]{Data Availability}), as is
done for SMHD \cite{cohan2018smhd} and eRisk \cite{lin2017}. To protect the
authors, the example posts in this paper are constructed or paraphrased, and
none is quoted from the corpus.

We built EmoCorpus so that screening errors on people who describe recovery
can be measured before screening tools are deployed. The corpus and models in
this paper are research tools for evaluating screening methods. They are not
designed for diagnosis and should not inform individual clinical decisions.
Every model we evaluated makes errors in both directions on recovery posts
(Section~\ref{sec:trajectory}), so any deployed system needs human review of
each consequential output. Both errors can cause harm. A false flag that
reaches someone who has recovered may undermine that recovery or discourage
them from sharing in the future, and a missed case is a missed chance to offer
support. These harms differ by setting, so the deploying institution should
choose and document the operating point deliberately.

The labels were produced by a commercial large language model, to which only
public post text was sent. They may inherit the model's biases or differ
systematically from clinical judgment. Our agreement study
(Section~\ref{sec:dataset}) measures this risk, but it cannot remove it.

\section*{Acknowledgment}

This work received no specific funding. The authors conceived the study,
designed the annotation scheme and evaluation protocol, built the corpus,
conducted the 200-post agreement study, trained and evaluated all models, and
carried out and interpreted every analysis. The first author reviewed about
10{,}000 annotations by hand. The annotation labels were generated by Gemini
3.1 Pro with the authors' DSM-5-derived prompt (Section~\ref{sec:dataset}),
and the Ethics Statement discusses the implications. Large language models,
mainly Claude (Anthropic) and Gemini (Google), were used to edit, condense and
reword text in all sections of the manuscript, to format tables, and to write
and debug analysis and verification code. The authors checked every
AI-assisted passage and every reported number against the experimental
outputs. All ideas, analyses and conclusions are the authors' own.

\section*{Conflicts of Interest}

The authors declare no conflicts of interest.

\bibliographystyle{IEEEtran}
\bibliography{ref}

\end{document}